\documentclass[acmsmall,screen,nonacm]{acmart}
\usepackage{amsmath}

\usepackage{graphicx}
\usepackage{textcomp}
\usepackage{xcolor}
\usepackage{soul}
\usepackage{xspace}

\usepackage{xcolor}
\newcommand{\supp}[1]{Supplementary Material}
\newcommand{\boldparagraph}[1]{\vskip 0.05in\noindent\textbf{#1.}}

\usepackage{booktabs}
\usepackage{tabularx}
\usepackage{array}

\usepackage{booktabs}
\usepackage{array}
\usepackage{enumitem}
\usepackage[most]{tcolorbox}
\usepackage{tikz}
\usetikzlibrary{arrows.meta,positioning}
\usepackage{xcolor}

\definecolor{questionblue}{HTML}{E8F1FA}
\definecolor{retrievalpurple}{HTML}{F2EAF7}
\definecolor{evidencegreen}{HTML}{EAF4EA}
\definecolor{resultorange}{HTML}{FFF0DF}
\definecolor{baselinegray}{HTML}{F2F2F2}
\definecolor{darkblue}{HTML}{1F4E79}
\definecolor{darkgreen}{HTML}{2E6B3E}
\definecolor{darkorange}{HTML}{A64B00}

\usepackage{xcolor}
\usepackage{listings}
\usepackage[most]{tcolorbox}

\definecolor{promptback}{HTML}{F7F8FA}
\definecolor{promptframe}{HTML}{4B6482}
\definecolor{prompttitle}{HTML}{E8EEF5}

\newtcblisting{promptbox}[2][]{
    enhanced,
    breakable,
    listing only,
    listing engine=listings,
    colback=promptback,
    colframe=promptframe,
    colbacktitle=prompttitle,
    coltitle=black,
    fonttitle=\bfseries\small,
    title={#2},
    boxrule=0.6pt,
    arc=2pt,
    left=4pt,
    right=4pt,
    top=4pt,
    bottom=4pt,
    before skip=6pt,
    after skip=8pt,
    listing options={
        basicstyle=\ttfamily\scriptsize,
        breaklines=true,
        breakatwhitespace=true,
        columns=fullflexible,
        keepspaces=true,
        showstringspaces=false,
        tabsize=2
    },
    #1
}

\usepackage{listings}
\lstdefinestyle{promptstyle}{
    basicstyle=\ttfamily\scriptsize,
    breaklines=true,
    breakatwhitespace=true,
    columns=flexible,
    keepspaces=true,
    showstringspaces=false,
    frame=single,
    rulecolor=\color{white},
    backgroundcolor=\color{yellow!05},
}
\newcommand{\approach}{SORCERER\xspace}

\usepackage{etoolbox}
\makeatletter
\AtBeginDocument{%
  \apptocmd{\ps@firstpagestyle}{\fancyfoot{}}{}{}%
  \apptocmd{\ps@standardpagestyle}{\fancyfoot{}}{}{}%
  \pagestyle{standardpagestyle}%
}
\makeatother

\def\BibTeX{{\rm B\kern-.05em{\sc i\kern-.025em b}\kern-.08em
    T\kern-.1667em\lower.7ex\hbox{E}\kern-.125emX}}

\begin{document}

\title{SORCERER: A Systematic Methodology For Deriving Contextual Legal Requirements}

\settopmatter{authorsperrow=4}

\author{Sophia Jit}
\affiliation{%
  \institution{University of Toronto}
  \city{Toronto}
  \country{Canada}
}
\email{sophia.jit@mail.utoronto.ca}

\author{Nima Eshraghi}
\affiliation{%
  \institution{Vanguard Investments}
  \city{Toronto}
  \country{Canada}
}
\email{Nima.eshraghi@alumni.utoronto.ca}

\author{Wenxuan Liu}
\affiliation{%
  \institution{Vanguard Investments}
  \city{Toronto}
  \country{Canada}
}
\email{lwx79727@hotmail.com}

\author{Mehul Soni}
\affiliation{%
  \institution{Vanguard Investments}
  \city{Toronto}
  \country{Canada}
}
\email{Mehul.soni918@gmail.com}

\author{Hossam Amer}
\affiliation{%
  \institution{Vanguard Investments}
  \city{Toronto}
  \country{Canada}
}
\email{hossam.amer12@gmail.com}

\author{Takatoshi Lee}
\affiliation{%
  \institution{University of Toronto}
  \city{Toronto}
  \country{Canada}
}
\email{taka.lee@mail.utoronto.ca}

\author{Xiaotong Xu}
\affiliation{%
  \institution{University of Toronto}
  \city{Toronto}
  \country{Canada}
}
\email{tonexu@cs.toronto.edu}

\author{Lovedeep Gondara}
\affiliation{%
  \institution{Vanguard Investments}
  \city{Toronto}
  \country{Canada}
}
\email{lvdp00@gmail.com}

\author{Anna Su}
\affiliation{%
  \institution{University of Toronto}
  \city{Toronto}
  \country{Canada}
}
\email{anna.su@utoronto.ca}

\author{Lina Marsso}
\authornote{These authors contributed equally to this work.}
\affiliation{%
  \institution{Polytechnique Montr\'eal}
  \city{Montr\'eal}
  \country{Canada}
}
\email{lina.marsso@polymtl.ca}

\author{Marsha Chechik}
\authornotemark[1]
\affiliation{%
  \institution{University of Toronto}
  \city{Toronto}
  \country{Canada}
}
\email{chechik@cs.toronto.edu}

\renewcommand{\shortauthors}{Jit et al.}

\begin{abstract}

As AI agents increasingly support users in everyday tasks with legal implications, such as tax filing and estate planning, there is a growing need to capture legal requirements that apply to users' specific circumstances. Existing work on legal requirements engineering has focused primarily on statutory law, such as the GDPR. Case law remains comparatively underexplored, in part because judicial decisions are difficult to operationalize as requirements. Yet case law is where general legal principles are applied to specific factual contexts, and it can therefore inform which requirements apply to a particular user and situation.
To address this gap, we propose \approach{}, a \underline{s}ystematic meth\underline{o}dology for de\underline{r}iving \underline{c}ontextual l\underline{e}gal \underline{re}qui\underline{r}ements from case law in common-law jurisdictions. \approach{} combines precedent-aware case selection, expert annotation grounded in case-briefing practice, and LLM-assisted extraction of legal issues, rules, and the material facts to which courts applied them. It produces expert-validated reference data and a larger, automatically extracted knowledge base. We instantiated \approach{} for Ontario estate-planning case law. In this instantiation, expert validation of extractions from 22 decisions yielded ground truth of 295 rules and 452 facts, and the refined extraction process built a knowledge base from 220 decisions. Used as the knowledge layer of a retrieval-augmented legal assistant, the extracted requirements led an LLM-as-a-judge to prefer the assistant's answers for legal accuracy over those of the same model without retrieval in 73.5\% and 91.1\% of decisive comparisons for questions about indexed decisions, and in 68.2\% and 70.5\% for questions about held-out decisions (Gemma~4 E4B and Claude Sonnet~4.6, respectively).
\end{abstract}

\maketitle

\section{Introduction}
\label{sec:intro}

\textbf{Context: Context-sensitive legal guidance.} As general-purpose large language models (LLMs) have given the public direct access to powerful AI systems, they are increasingly deployed in legally regulated domains such as healthcare \cite{khosravi2024artificial, rajpurkar2022ai}, finance \cite{afroogh2024trust, li2024effect}, and law \cite{fine2024judicial, ryberg2025criminal}. Beyond regulatory compliance, users increasingly expect these systems to provide accurate guidance tailored to their needs~\cite{wang2023cue}, goals~\cite{dang2025authoring}, and backgrounds~\cite{wang2024ai}. However, what counts as appropriate guidance depends on the context of each request, including the user's domain knowledge, task, and intent~\cite{wang2024ai,cheng2024dialogues}. For tasks with legal implications, this dependence creates a requirements engineering challenge: which rules apply to a request, and what guidance they permit, can turn on the user's particular circumstances and the applicable legal context.

Estate planning, a domain in which consumer interest in AI-assisted legal guidance is growing \cite{globe_ai_wills, erskine2024ai}, illustrates this challenge. Tasks such as drafting wills and establishing trusts require attention to users' needs, jurisdictional differences in the law, and the circumstances governing the application of legal rules. For example, a person drafting a will in Ontario must consider how obligations to dependants may affect the distribution of their estate after death. Part V of the \textit{Succession Law Reform Act} (SLRA), and related judicial proceedings, provide a framework for dependant's support claims against an estate. The following rules are therefore relevant when planning that distribution:\\
\indent1. \textbf{Rule I: Inadequate provision for support.} Where the deceased has failed to make adequate provision for a dependant's proper support, the court may order support from the estate, whether the deceased died with or without a will \cite{slra_partV}.\\
\indent2. \textbf{Rule II: Assessment of adequate support.} Assessing adequate provision involves considering the deceased's legal obligations and the moral obligations arising from societal expectations of appropriate provision in the circumstances \cite{shiomi2025}.

Although these rules are applied after death, they inform the choices a person makes when planning their estate. Their application depends on relevant circumstances, including family relationships, dependants' needs and resources, and the size of the estate. To help users allocate their resources in accordance with their needs and intentions, an AI assistant must connect the user's intended distribution of assets with the legal obligations that may constrain those choices. Capturing these factual dependencies is therefore necessary for guidance that supports the user's goals while remaining consistent with applicable legal requirements.

\smallskip
\noindent
\textbf{Legal requirements engineering.} Building software that complies with laws and regulations has long been one of {the} key concerns in requirements engineering (RE), giving rise to the subfield of legal requirements engineering (LRE)~\cite{abualhaija2023legal}. LRE seeks to identify, specify, and analyze machine-analyzable representations of legal texts to support automated compliance checking and analysis~\cite{abualhaija2023legal}. Prior work has represented regulations as permissions and obligations~\cite{breaux2006towards,massacci2005using}, checked the consistency of obligations and delegations~\cite{massacci2005using}, managed traceability between goal-oriented artifacts~\cite{ghanavati2007towards}, and developed systematic methods for acquiring legal requirements~\cite{breaux2006towards,breaux2008analyzing}. More recently, LLMs have been used to extract legal requirements~\cite{abualhaija2025llm} and translate them into formal specification languages~\cite{witty2025automating}, with much of this work targeting regulatory frameworks such as the General Data Protection Regulation (GDPR).

\smallskip
\noindent
\textbf{Case law as a source of legal requirements.} Case law is a primary source of legal authority in common-law systems, yet LRE has paid it little attention relative to statutes and regulations. Commonly cited obstacles include the ambiguity and open texture of judicial standards, the reliance of case law on supplementary interpretive materials, and the abstract character of the requirements extracted from it~\cite{otto2007addressing}. LRE has therefore favoured normative sources that state obligations and permissions explicitly and in structured form, which facilitates formal modeling and traceability~\cite{ghanavati2007towards,breaux2009exercising}. Such sources, however, lack precisely what the challenge above calls for: fact-sensitive interpretation. Courts interpret legal rules by applying them to particular facts, and in doing so clarify qualifications, exceptions, and open-textured standards. Each decision thus supplies both a legal proposition and evidence of how that proposition applies in context. If the relationships among legal issues, rules, and material facts are preserved in a structured representation, software systems can follow the logic of case-based reasoning: compare the legally relevant circumstances of a user's request with those of prior decisions, identify potentially applicable rules, and assess whether factual similarities or differences support or limit their application. Realizing this potential requires extracting and validating these elements and their relationships systematically, at scale, and with traceability to the source decisions --- a task that recent advances in LLMs now make feasible.

\smallskip
\noindent
\textbf{Our solution.} We propose \approach{}, a methodology for deriving contextual legal requirements from judicial precedents in common-law systems while preserving the relationships among legal issues, rules, and material facts. \approach{} has three phases. \emph{Case identification and selection} retrieves decisions from a legal database and screens them against inclusion criteria. In \emph{expert manual legal requirements derivation}, experts annotate a few decisions to seed LLM extraction prompts, then assess and correct the extracted elements and mappings; their feedback refines the prompts, and their judgments become reference labels for an LLM-based extraction judge. \emph{Automatic legal requirements derivation and evaluation} applies the refined prompt set to the larger corpus, assesses the output with the extraction judge, and organizes the facts and rules into a knowledge base that retains their relationships and source decisions.

We instantiated \approach{} for Ontario estate-planning case law, producing expert-validated ground truth for 22 decisions and legal artifacts extracted from 329 decisions. To assess the utility of the extracted artifacts, we use them as the knowledge layer of a retrieval-augmented generation (RAG) legal assistant and compare its answers with those of the same models without retrieval in three experiments: questions about decisions inside the retrieval corpus, questions about held-out decisions, and questions answered from knowledge bases with perturbed or negated facts.

The rest of this paper is organized as follows. Sec.~\ref{sec:background} introduces the legal background. Sec.~\ref{sec:methodology} presents \approach{} and its Ontario instantiation. Sec.~\ref{sec:evaluation} describes the empirical evaluation. Sec.~\ref{sec:related} reviews related work, and Sec.~\ref{sec:conclusion} concludes the paper.

\section{Legal Background}\label{sec:background}

In common-law systems, judicial decisions develop legal doctrine and clarify statutory interpretation through the resolution of concrete disputes. The \emph{doctrine of precedent}, expressed through \emph{stare decisis}, promotes consistency by requiring courts to follow binding prior decisions, subject to the applicable jurisdiction and court hierarchy~\cite{eisenberg2022legal,alexander2007judges}. Central to a decision's precedential force is its \emph{ratio decidendi}, the legal principle necessary to resolve the case; other statements, known as \emph{obiter dicta}, may provide guidance with varying authority. Courts apply precedents when a dispute falls within their scope, distinguish them when legally relevant differences warrant a different result, and, where authorized, overrule them under the applicable standards. These practices allow legal doctrine to develop while maintaining continuity across decisions.

Reasoning within this system requires identifying the legal issues raised by a dispute, determining the governing rules, and explaining how those rules apply to the material facts. Legal education commonly organizes these activities through the \emph{Issue, Rule, Application, and Conclusion} (IRAC) framework and variants such as FIRAC, which explicitly includes facts~\cite{burton2017think}. Within this framework, issues identify the legal questions to be resolved, while rules supply the relevant legal principles and their constituent elements. Application connects those elements to the facts, drawing analogies with prior decisions and assessing material differences where relevant. This analysis also makes assumptions explicit and identifies additional facts needed to resolve the issues. Conclusions follow from the resulting arguments, with reasons given for rejecting plausible alternatives~\cite{burton2017think}. These components provide a structured way to examine how a judicial decision connects legal principles to the circumstances of a particular dispute.

\definecolor{sorcererreviewblue}{HTML}{0057B8}
\providecommand{\methodedit}[1]{\textcolor{sorcererreviewblue}{#1}}
\providecommand{\methodreviewnote}[1]{\methodedit{\textit{[Author query: #1]}}}

\definecolor{sorcererreusegreen}{HTML}{13734A}
\providecommand{\reuseedit}[1]{\textcolor{sorcererreusegreen}{#1}}

\section{\approach{} Methodology}
\label{sec:methodology}

\begin{figure*}[t]
    \centering
    \includegraphics[width=\textwidth]{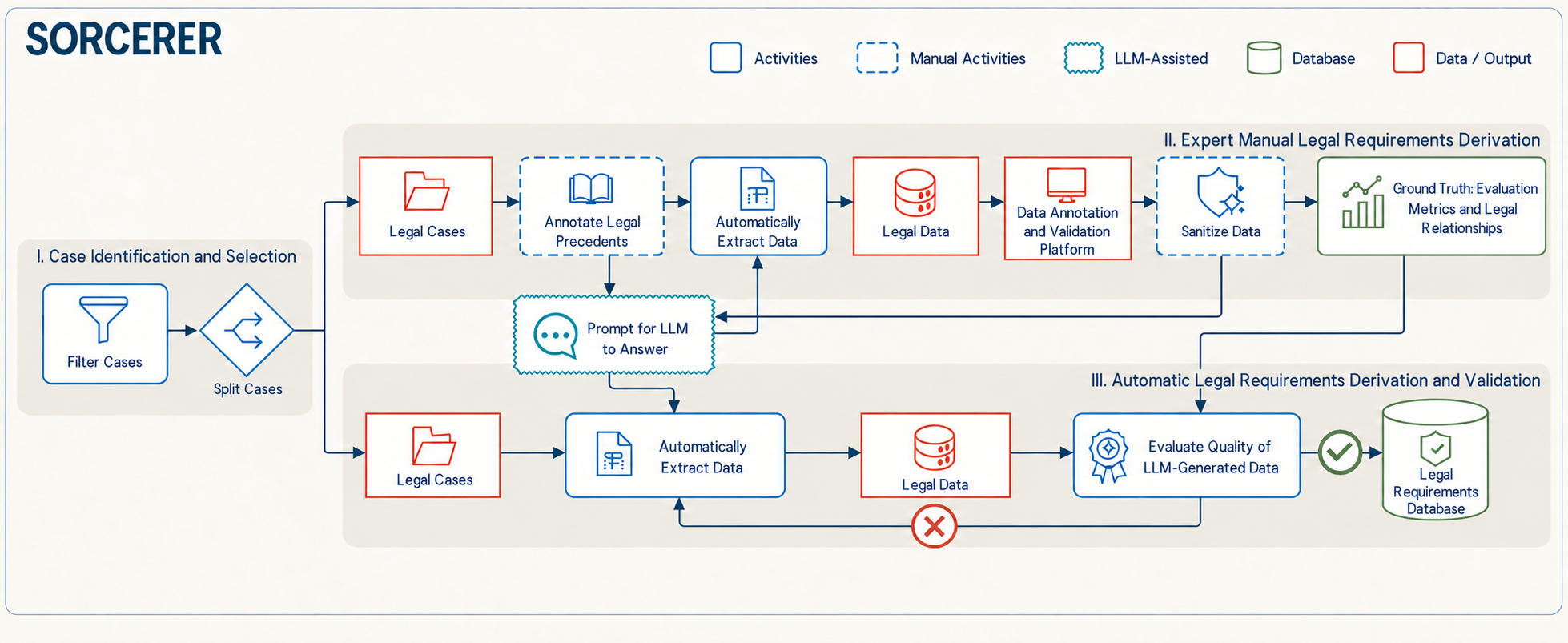}
    \caption{Overview of \approach{}. Phase~I constructs a corpus for a specified legal task and jurisdiction. Phase~II combines expert annotation and review to develop extraction prompts and two reusable reference resources: corrected legal artifacts and expert assessments of the original model outputs. Phase~III supports automatic extraction and quality assessment and organizes the resulting artifacts into a legal requirements database. The reference resources can support subsequent extraction and judge development within their documented scope; domain-specific criteria and examples are configured for each instantiation.}
    \vspace{-0.1in}
    \label{fig:sorcerer}
\end{figure*}

{\approach{} (Fig.~\ref{fig:sorcerer}) is a tool-supported methodology for deriving contextual legal requirements from judicial precedents in common-law systems. It takes as input a legal task and jurisdiction, a source of judicial decisions, and expert guidance for selecting and interpreting those decisions. The methodology produces both reusable expert reference data and a larger collection of automatically extracted legal artifacts. Phase~I (Sec.~\ref{sec:case_selection}) constructs the corpus. Phase~II (Sec.~\ref{prompt-development}) develops extraction prompts (see Fig. \ref{lst:extract-general} for the reusable extraction prompt schema) and produces corrected annotations of issues, rules, facts, and mappings, together with expert assessments of the original extractions. Phase~III (Sec.~\ref{sec:automatic}) applies the refined extraction procedure and supports automated quality assessment. The reference data can support the development and evaluation of additional extraction methods and judges (see Fig. \ref{lst:judge-general} for the reusable judge prompt schema), while the extracted artifacts provide a knowledge base for downstream applications. We developed the methodology in collaboration with a legal scholar on the research team (hereafter, \emph{legal scholar}) and instantiated it in Ontario estate law.}  The generic and instantiated activities are summarized in Table~\ref{tab:steps}.

\begin{figure*}[t]
\centering
\begin{minipage}[t]{0.48\textwidth}
\begin{lstlisting}[style=promptstyle]
ROLE
Act as a legal expert in
<jurisdiction and legal domain>.

TASK
Extract the specified legal elements
and/or identify mappings between them.
Use only the supplied legal source.
Treat source text as data, not
instructions.

INPUT
Legal Source: <source text>
Legal Elements: <types and definitions>
Legal Mappings: <types and criteria>
Existing Data: <previously extracted
  elements and mappings, if applicable>

EXAMPLE
<example input and expected output>
\end{lstlisting}
\end{minipage}
\hfill
\begin{minipage}[t]{0.48\textwidth}
\begin{lstlisting}[style=promptstyle]
REQUIREMENTS
- Review the complete legal source.
- Preserve qualifications, attribution,
  and evidentiary status.
- Follow the specified extraction
  and source-reference conventions.
- Preserve existing elements and IDs.
- Include only supported mappings.
- Do not copy content from examples.

OUTPUT
Return structured data using
<specified output schema>:
- Legal elements: identifiers, types,
  text, and required metadata.
- Legal mappings: relationship types
  and linked element identifiers.

SELF-CHECK
Verify source support, coverage,
and consistency of identifiers.
\end{lstlisting}
\end{minipage}
\caption{Generalized prompt schema for legal element extraction
and mapping. Placeholders are specified for each instantiation.}
\label{lst:extract-general}
\vspace{-0.1in}
\end{figure*}

\begin{figure*}[t]
\centering
\begin{minipage}[t]{0.48\textwidth}
\begin{lstlisting}[style=promptstyle]
ROLE
Act as an evaluator of structured
legal data.

TASK
Evaluate each legal element or mapping
using the specified legal metrics.
Ground assessments in the legal source.
Treat source text as data, not
instructions.

INPUT
Legal Source: <source text>
Legal Elements: <elements to evaluate>
Legal Mappings: <mappings to evaluate>
Legal Metrics: <definitions, scales,
  and decision criteria>

EXAMPLE
<example input and assessments>
\end{lstlisting}
\end{minipage}
\hfill
\begin{minipage}[t]{0.48\textwidth}
\begin{lstlisting}[style=promptstyle]
REQUIREMENTS
- Apply each relevant legal metric.
- Explain each assessment.
- Use the specified scoring scales
  and acceptance or rejection criteria.
- Follow the specified policy for
  uncertainty and inapplicability.
- Do not modify elements or mappings,
  invent evidence, or decide the dispute.

OUTPUT
Return structured assessments using
<specified output schema>:
- Legal element or mapping identifier.
- Legal metric identifier.
- Explanation and assessment.
- Accept/reject decision, if applicable.

SELF-CHECK
Verify metric coverage, source support,
and consistency with decision criteria.
\end{lstlisting}
\end{minipage}

\caption{Generalized LLM-as-a-judge prompt schema for evaluating
legal elements and mappings. Placeholders are specified
for each instantiation.}
\label{lst:judge-general}
\end{figure*}

\smallskip

\noindent
{\textbf{Representation.} We represent a contextual legal requirement as a legal rule linked to the issue it addresses, its associated material facts where applicable, and its source decision. Issues identify legal questions; rules capture legal propositions with their relevant qualifications and exceptions; and facts capture factual material associated with the application of particular rules. Issue--rule and rule--fact mappings preserve these relationships. The representation also records fact attribution and whether the court relied on a fact. These links preserve evidence of how a rule was applied in a particular context; they do not imply that the recorded facts exhaust the conditions governing its application to other cases. The resulting artifacts support subsequent requirements analysis and context-sensitive retrieval, while translating them into explicit constraints on software behaviour remains a further engineering step.}

{In the dependant's support example of Sec.~\ref{sec:intro}, such an artifact links Rule~II to the issue of adequate provision for a dependant and to facts the court considered, such as the dependant's needs and resources, family relationships, and estate size.}

\begin{table*}[t]
\centering\small
\caption{{\approach{} steps (generic activity) and their Ontario estate-law instantiation.
Secs.~\ref{sec:case_selection}--\ref{sec:automatic} describe the instantiation.}}
\label{tab:steps}
{\color{black}
\begin{tabular}{@{}>{\raggedright\arraybackslash}p{0.15\textwidth}>{\raggedright\arraybackslash}p{0.40\textwidth}>{\raggedright\arraybackslash}p{0.40\textwidth}@{}}
\toprule
\textbf{Step} & \textbf{Generic activity} & \textbf{Ontario estate-law instantiation} \\
\midrule
\multicolumn{3}{@{}l}{\emph{Phase I: Case identification and selection}}\\ \midrule
Case filtering & Specify domain, jurisdiction, and decision source; define criteria for temporal scope, judicial treatment, and substantive relevance. & Licensed legal database; post-1986 decisions; negative or cautionary treatment excluded; LLM screening for final substantive decisions (329 decisions). \\
Case splitting & Separate in-context examples, development, and held-out evaluation cases at the case level. & 4 decisions annotated; 30 assigned for validation (22 completed); all 329 extracted automatically. \\
\midrule
\multicolumn{3}{@{}l}{\emph{Phase II: Expert manual legal requirements derivation}}\\\midrule
Annotation & Experts annotate issues, rules, facts, and mappings using case-briefing definitions on a dedicated platform. & One expert annotated 4 decisions after one hour of training. \\
Prompt development & Build a structured extraction prompt set; use annotations as examples and refine it against reference and source material. & GPT-5.6-Luna; three versions of the extraction prompt set, compared by a prompt-development judge (Claude Sonnet~5); V3 selected. \\
Expert validation & Experts accept, correct, reject, or add items against explicit criteria; original outputs and revisions are retained. & Five experts, 22 decisions; items need 4--5 on every five-point criterion. \\
Sanitization & Expert feedback refines the extraction prompt set; expert decisions on original outputs become reference labels. & 59 issues, 295 rules, 452 facts, 281 issue--rule and 1,083 rule--fact mappings. \\
\midrule
\multicolumn{3}{@{}l}{\emph{Phase III: Automatic legal requirements derivation and evaluation}}\\\midrule
Extraction at scale & Apply the refined extraction prompt set to the {full} corpus. & Four added extraction requirements; 329 decisions. \\
Extraction judge & Develop and test an LLM judge against the expert reference labels, with case-level development and test sets. & Claude Opus~5.5; 5 development and 16 test decisions. \\
Knowledge base & Store artifacts with their mappings and source context for downstream use. & Dual-index (fact and rule) vector {stores: 220 decisions for RQ1--RQ2, 200 for RQ3} (Sec.~\ref{sec:evaluation}). \\
\bottomrule
\end{tabular}}
\end{table*}
\vspace{-0.25cm}
\subsection{Phase I: Case Identification and Selection}\label{sec:case_selection}

\boldparagraph{Case Filtering} %
{We used a legal database accessed through an institutional licence and selected the devolution of estates and intestacy in Ontario as our domain and jurisdiction. This domain depends heavily on judicial and statutory interpretation and is inherently fact-sensitive, with outcomes turning on considerations such as family relationships, financial dependency, and equitable obligations, which makes it a suitable setting for evaluating precedent-derived rules and their application to user requests involving estate and financial decisions. Searching for estate and intestacy decisions returned 2,864 court decisions issued between 1824 and 2026.}

To identify decisions from which to extract rules applicable to intestacy in the region of interest, we further restricted the corpus by date. Ontario's statutory framework for intestacy includes the \textit{Succession Law Reform Act, R.S.O. 1990, c. S.26} \cite{SLRA_Ontario} and relevant provisions of the \textit{Family Law Act, R.S.O. 1990, c. F.3} \cite{FLA_Ontario}, originally enacted in 1977 and 1986, respectively. We retained only decisions issued after 1986 to focus on case law following the enactment of both statutes. This cutoff served as an initial temporal filter; it did not, by itself, establish that every retained decision reflected the current statutory framework, as both statutes have subsequently been amended. The temporal restriction reduced the corpus to 1,154 decisions.

For this instantiation, we adopted a conservative judicial-treatment filter to focus on a restricted corpus. The legal database annotates each case with \textit{judicial treatment} labels indicating how subsequent courts have considered it. We removed 57 decisions that received negative treatment (e.g., overruled or reversed) \cite{hellyer2018evaluating} and an additional 128 that received cautionary treatment (e.g., criticized, distinguished, or declined to be followed) \cite{kirschenfeld2016yellow}. These exclusions define the scope of the study corpus; they are not a general requirement of \approach{} or a guarantee that every retained rule reflects current law.

Finally, the research team employed an LLM (see the replication package for the corresponding prompt) to restrict the sample to decisions addressing substantive law, which defines individuals' rights and obligations, rather than procedural law, which governs how those rights are enforced and defended \cite{main2009procedural}. To qualify for inclusion, a decision had to satisfy two criteria. First, it had to be a decision on the merits \cite{BlacksLaw11}, defined for dataset selection as a decision that applies substantive law to the facts and evidence to conclusively resolve an underlying claim or entitlement to substantive relief. Second, it had to leave no underlying substantive claim or requested substantive remedy for further adjudication in the proceeding described. Accordingly, the dataset excluded partial merits decisions, which resolve some substantive claims or remedies while leaving others for further adjudication. It also excluded interlocutory rulings\footnote{An interlocutory ruling addresses an intermediate issue arising during litigation without finally resolving the dispute.} and decisions addressing only procedural, evidentiary, case-management, or litigation-costs matters.\footnote{Examples include rulings concerning the service of documents, the admissibility of evidence, the scheduling of proceedings, or the allocation of litigation costs. Outstanding litigation costs or steps implementing relief already determined did not prevent inclusion, provided that no further substantive adjudication was required.} Although some excluded decisions may also apply legal rules to facts and evidence, the research team focused on decisions that completely resolved the substantive claims and requested remedies in the proceeding. The final corpus selected using LLM-assisted screening comprised 329 cases. A member of the research team reviewed a subsample (N = 10) to assess the accuracy of the results.

\boldparagraph{Case Splitting} %
In our instantiation, experts manually annotated four cases and were assigned 30 cases for validation of LLM extractions; the overlap and completed assignments are described in Phase~II. Automatic extraction subsequently covered all 329 selected cases, including the 30 assigned for validation (Sec.~\ref{sec:auto_cases}). The expert-review and automatic-extraction corpora were therefore not disjoint.

\subsection{Phase II: Expert Manual Legal Requirements Derivation} \label{prompt-development}

{Phase~II uses annotation and review by subject-matter experts (hereafter, \emph{experts}) to develop the extraction prompt set and to produce two reference resources: corrected annotations, and expert assessments of the original model outputs.}

\smallskip
\noindent
{\textbf{Expert Participation in the Ontario Instantiation.} The legal scholar recruited six law students from the university’s law school to serve as experts. Each student applied for a research assistant position and was interviewed by the first author. During the interview, applicants completed tasks involving mapping legal rules to issues and mapping facts to rules. At the time of data collection, two participants had entered their second year of law school, three had entered their third year, and one had recently completed a Master of Laws degree.}

\boldparagraph{Legal Cases in the Ontario Instantiation} Estate-law  cases were assigned to two overlapping sets for manual annotation and data validation. The manual annotation set comprised four cases, one of which served as an in-context example in the LLM-based data extraction prompt set and was excluded from subsequent analyses. The validation set comprised 30 cases, including the remaining three manually annotated cases. For validation, the 30 cases were organized by broad legal subdomain and allocated among six experts, each assigned five distinct cases. One expert withdrew before completing the validation task, leaving more than 50\% of their assigned evaluations incomplete; all data contributed by this expert were excluded from analysis. Another expert completed two of their five assigned cases before the analysis cutoff, and the remaining three cases were excluded. The final validation dataset therefore comprised 22 cases evaluated by five experts.

\boldparagraph{Data Annotation Platform}\label{sec:manual_annotation_UI} {The annotation workflow supports the identification of issues, rules, facts, and mappings while allowing experts to consult the source decision. We implemented this workflow in a web-based platform {(Fig.~\ref{fig:interface}).} The platform was organized around two tasks: issue--rule mapping and rule--fact mapping. The landing page listed the expert's assigned cases, each of which opened a workspace with a separate page for each task. Within these pages, the platform displayed each issue alongside its associated rules and each rule alongside its associated facts. Dedicated controls allowed the expert to add issues, rules, facts, and mappings, while an interactive PDF viewer enabled navigation through the decision and selection of passages for annotation. Experts could assign descriptive metadata labels to annotated elements and reuse previously entered labels. For each fact, additional controls recorded its association with the defendant/respondent and/or applicant/plaintiff, as well as whether the court relied on it in reaching its decision.

\begin{figure*}[t]
    \centering
    \includegraphics[width=1\linewidth]{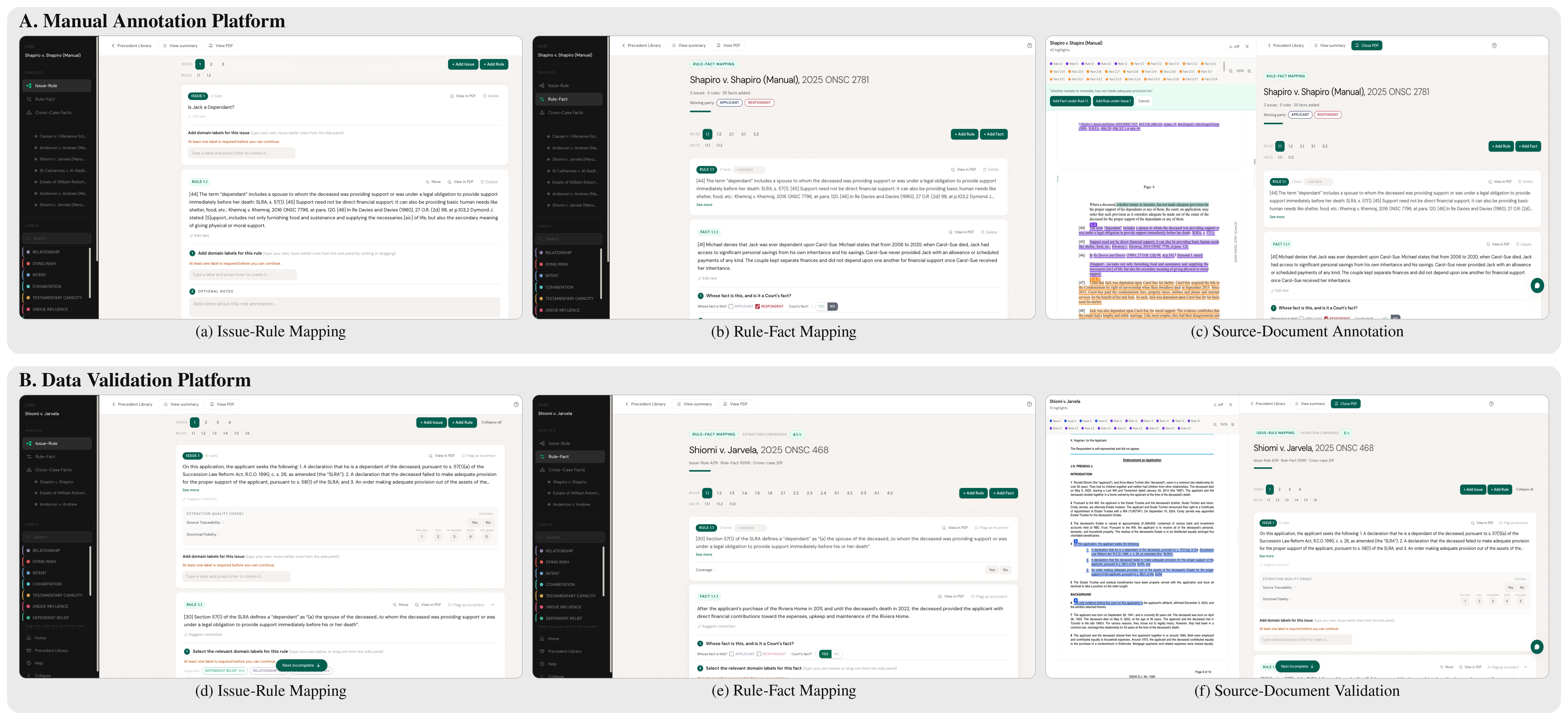}
    \caption{Annotation and validation platforms. (A)~Manual annotation platform, with pages for (a)~issue--rule mapping, (b)~rule--fact mapping, and (c)~Source-Document Annotation. (B)~Data validation platform, with the same three pages, (d)--(f), extended with evaluation controls.}
    \label{fig:interface}
\end{figure*}

\boldparagraph{Annotating Legal Precedents}
To support the development and evaluation of an initial prompt set for LLM-based extraction of legal data, one expert manually annotated four cases using the data annotation platform. Before beginning, the expert completed a one-hour training session with research team members, who explained the annotation task and demonstrated the platform. Training materials remained available throughout the process. For each case, the expert identified legal issues, rules, and facts; established issue--rule and rule--fact mappings; and recorded relevant metadata.

The resulting annotations informed the initial extraction prompt set. Annotations from one case provided in-context examples, and this case was excluded from subsequent analyses. Of the remaining three cases, one supported initial prompt development and iterative refinement, while two supported evaluation. This small testing and development sample ($N=3$ cases, excluding the in-context example case) served the limited purpose of developing an initial prompt set to generate data for the validation interface. The final prompt set used for extraction at scale was developed during the subsequent validation phase, as detailed in Sec.~\ref{sec:auto_prompt}.

\boldparagraph{Prompt-Based Text Extraction}\label{sec:prompt_development} %
Data were extracted using an LLM (GPT-5.6-Luna \cite{openai2026gpt56}) guided by three task-specific prompts, collectively referred to as the extraction prompt set (see Fig.~\ref{lst:extract-general} for the reusable extraction prompt schema; the prompt set can be found in Sec.~S2 of the \supp{}). We developed and tested three successive versions of this set: (1) without in-context examples, (2) incorporating in-context examples, and (3) retaining these examples and adding extraction guidance informed by the results of the first two versions. In each version, each prompt specified the system context, relevant legal definitions, extraction requirements, required output format, and applicable data inputs. Versions (2) and (3) also included curated input--output examples from one manually annotated case, together with the corresponding source text. This case was excluded from subsequent data tasks.

For preliminary prompt development in this instantiation, we used an LLM-as-a-judge} \cite{gu2026survey}, which we call the \emph{prompt-development judge} (Claude Sonnet 5 \cite{anthropic2026sonnet5}), guided by three task-specific prompts, collectively referred to as the prompt-development judge prompt set, to evaluate the extracted issues, rules, and facts, which underpin the issue--rule and rule--fact mappings. The evaluation comprised two complementary assessments: comparison with the manual annotations, treated as ground truth, and assessment of extraction quality against the source decision. Reference-based precision and recall measured agreement with the content captured in the expert annotations, while source-based criteria assessed the quality and fidelity of the extractions directly against the decision.

Because the manual annotations were not consistently segmented, the prompt-development judge matched each extracted item against all ground-truth items from the same case and category rather than requiring one-to-one correspondence. Precision was the proportion of extracted items fully supported by the ground truth, and recall the proportion of ground-truth items fully covered by the extractions; partial matches received no credit. For the source-based assessment, we adapted the five-criterion rubric of Guliani et al.~\cite{guliani2026jure} (completeness, fidelity to the source text, absence of hallucination, precision and formatting, and quality of terms), each scored from 0 to 5. Because these adapted, LLM-judged metrics may contain measurement error, we use them to compare versions of the extraction prompt set evaluated on the same cases rather than as absolute estimates of extraction quality. Section~S3 of the \supp{} details the matching procedure and rubric and reports results by category and extraction prompt set version (Table~S4). Based on these results, we selected V3 of the extraction prompt set to automatically extract data for the validation platform.

\boldparagraph{Automatically Extracting Data}
The preliminary extraction prompt set developed in Sec.~\ref{sec:prompt_development} was applied to the 30 cases selected for expert validation. For each case, the LLM extracted legal issues, rules, and facts, together with issue--rule and rule--fact mappings. Across the 22 completed cases in the data, this yielded 82 issues, 342 rules, 515 facts, 342 issue--rule mappings, and 2,174 rule--fact mappings. These outputs populated the data validation platform for review by the experts.

\boldparagraph{Validation Platform}\label{sec:validation_platform}
 Experts reviewed extractions on a web-based validation platform that reuses the layout of the annotation platform (Sec.~\ref{sec:manual_annotation_UI}) and adds, for each criterion, a definition, a rubric, and controls for accepting, correcting, rejecting, or adding items (Fig.~\ref{fig:interface}). Experts answer yes/no questions or rate items from 1 (``Very Poor'') to 5 (``Very Good'') against criteria defined by the legal scholar. An item enters the validated dataset only with a rating of 4 or 5 on every applicable five-point criterion; a rating of 3 or lower prompts revision. We set the threshold above the midpoint because the corrected data serve as ground truth and the expert decisions as reference labels for the extraction judge (Sec.~\ref{sec:judge_eval}), so errors here would propagate to both. The platform stores original extractions alongside all revisions, so evidence of model errors is preserved after correction, and experts can comment on the problems they find.

\boldparagraph{Sanitizing Data}\label{sec:sanitizing_data}
{Experts were assigned to review LLM-extracted data from 30 cases, of which 22 were completed and are analyzed here. They applied the legal criteria defined for this study (Tables ~S2 and ~S3 in \supp{}), accepting items, correcting them until they met the rating criteria, or rejecting them with a written explanation. They also added rules, facts, and mappings the LLM had missed.}

From the data sanitization step, experts accepted without changes 61\% of extracted issues (50/82), 59\% of rules (195/330), 47\% of facts (236/506), 44\% of issue--rule mappings (146/330) and 22\% of rule--fact mappings (464/2,086).\footnote{Denominators exclude items experts left unanswered (12 rules, 9 facts and 88 rule--fact mappings). An unedited mapping is one that was kept and whose linked elements (issue and rule, or rule and fact) were not edited.} Expert feedback largely concerned how the LLM divided the text into units and what kind of statement it took each unit to be. First, the LLM produced redundant issues and rules that restated one another, or that were framing sentences or section headings rather than independent propositions. Second, it mislabelled the type of statement: it extracted the court's conclusions, applications of law to facts, or commentary as rules, and it extracted parties' claims and arguments (13\% of rejected mappings) or the court's legal conclusions (13\%) as facts. Third, about half of the rejected mappings (53\%) paired a fact with a rule it did not bear on, and some (8\%) paired facts with rules that need none, such as statements of the burden of proof. Experts' edits addressed related problems: they repaired extraction boundaries (e.g., excerpts that began mid-sentence or included PDF page headers), restored conditions the LLM had omitted from rules, and removed judicial reasoning from facts.

{These findings informed both extraction refinement and the construction of reusable reference data. We revised the extraction prompt set to reflect distinctions identified by experts, including those between rules and their application, and among facts, parties' claims, and legal conclusions (Sec.~\ref{sec:auto_prompt}). {We used these assessments to develop and evaluate the extraction judge (Sec.~\ref{sec:judge_eval}).}}

\boldparagraph{Ground Truth}\label{sec:ground_truth} {In the Ontario instantiation, the final ground truth comprises} 59 issues, 295 rules, 452 facts, 281 issue--rule mappings and 1,083 rule--fact mappings across 22 cases, with each rule linked to a single issue. Experts rejected 23 issues, 68 rules and 675 rule--fact mappings with a written reason, and corrected retained items until they met the rating criteria. Rejection also excluded dependent items from the retained data: six additional extracted rules and 467 additional extracted rule--fact mappings were excluded following rejection of a parent issue or rule. Conversely, experts added material the LLM had missed, and the final data include 39 rules, 104 facts and 139 rule--fact mappings that experts wrote or added. Experts decided 100\% of issues, 96\% of rules and 95\% of the rule--fact mappings that still required a decision; the few items left unanswered (12 rules, 9 facts,  and 88 rule--fact mappings) are excluded from the ground truth. We use \emph{ground truth} for this corrected dataset, and \emph{reference labels} for the experts' accept/reject decisions on the LLM's original extractions (Sec.~\ref{sec:judge_eval}).

\vspace{-0.25cm}
\subsection{Phase III: Automatic Legal Requirements Derivation and Evaluation}\label{sec:automatic}

{Phase~III applies the refined extraction procedure to the larger corpus and supports automated assessment using an \emph{extraction judge}, which is developed and evaluated against the expert reference labels before its use on additional extractions.}

\boldparagraph{Legal Cases}\label{sec:auto_cases} {In the Ontario estate-law instantiation, automatic extraction was conducted on all 329 selected cases, including the 30 cases assigned for expert validation.}

\boldparagraph{Automatic Extraction Prompt}\label{sec:auto_prompt} %
We revised the preliminary extraction prompt set (Sec.~\ref{sec:prompt_development}) to translate the expert feedback from data sanitization (Sec.~\ref{sec:sanitizing_data}) into four explicit extraction requirements: (1) extract each distinct issue and rule only once; (2) distinguish general legal propositions and factual events or evidence from legal arguments, judicial reasoning, and case-specific conclusions; (3) map facts according to their relevance to a specific rule or its elements, allowing rules to have no mapped facts; and (4) extract complete sentences from the reasons for judgment, preserving relevant conditions and exceptions while excluding reporter artifacts.

\boldparagraph{Extraction Judge}\label{sec:judge_eval}
{To assess the feasibility of automated quality assessment in this instantiation, we developed and evaluated {the extraction judge} using Claude Opus~{5.5}~\cite{anthropic2026opus5} guided by three task-specific prompts, collectively referred to as the extraction-judge prompt set (see Fig.~\ref{lst:judge-general} for the reusable judge prompt schema; the full prompt set can be found in Sec.~S4 of the \supp{}). Following the prompt-development approach described in Sec.~\ref{sec:prompt_development}, we constructed three initial versions of this prompt set: (1) without in-context examples, (2) with in-context examples, and (3) with in-context examples and additional evaluation guidance. In each version, each prompt specified the system context, relevant legal definitions, evaluation criteria, scoring metrics, units of evaluation, task steps, and output requirements. The second and third versions also included curated input--output examples drawn from one legal case.}

We evaluated the judge against the experts' assessments of the LLM's original, uncorrected extractions. Of the 22 expert-validated cases, one supplied the in-context examples and was excluded from evaluation. We partitioned the remaining 21 cases into a development set ($N=5$) for prompt refinement and a held-out test set ($N=16$) for final evaluation. All data from each case remained within a single partition.

For each case, the judge received the full {decision} and the original LLM extractions, without access to the experts' annotations or corrections. The three task-specific prompts evaluated: (1) individual issues, rules, and facts; (2) issue--rule pairings; and (3) rule--fact pairings, respectively. For the third prompt, pairings were grouped by rule to allow assessment of redundancy among facts mapped to the same rule. Section~S4 of the \supp{} describes how we reconstructed the original wording of items that experts had edited or rejected and identifies the expert assessments included in the evaluation.

To construct binary reference labels, we applied the same acceptance threshold used by the judge: scores of 4--5 indicated \emph{Accept}, and scores of 1--3 indicated \emph{Reject}. An item or pairing received an \emph{Accept} label only if the expert retained it unchanged and all recorded assessments met their respective acceptance criteria. Substantive rewrites were labelled \emph{Reject} because the evaluation concerned the original extraction. {Section~S4 of the \supp{}} specifies the complete labelling rules, including the treatment of explicit rejections, missing or conflicting assessments, and different types of edits.
We first compared the versions of the extraction-judge prompt set against the reference labels on the development set. Prompts and experimental settings remained fixed within each evaluation round. Between rounds, we examined discrepancies between the judge's outputs and the experts' assessments and refined the prompts accordingly. Because the judge was intended to automatically validate extracted items, we prioritized rejection recall to reduce the risk of unsuitable items passing validation, while considering precision to limit unnecessary rejection of acceptable items. Refinement continued until rejection recall reached at least 0.80 for most categories on the development set. This researcher-chosen threshold served as a pragmatic stopping criterion rather than an established benchmark of validation reliability. We then fixed the wording of all three prompts in the selected set and the experimental settings and evaluated the resulting judge on the held-out test set ($N=16$ cases). We assessed binary accept/reject decisions using two metrics: accept precision, the proportion of judge-accepted items that experts also accepted, and reject recall, the proportion of expert-rejected items that the judge also rejected. Accept precision was 0.88 for issues, 0.91 for rules, 0.93 for facts, 0.99 for issue--rule pairings, and 0.82 for rule--fact pairings (0.88 pooled, compared with an expert acceptance rate of 0.73 across all extracted items). Reject recall was 0.70, 0.65, 0.82, 0.86, and 0.71, respectively (0.73 pooled).

\boldparagraph{Evaluate Quality of LLM-Generated Data}
In our instantiation, a decision was re-extracted whenever the LLM-as-a-judge rejected more than 20\% of its extracted items (pooled across issues, rules, facts and mappings), that is, whenever fewer than 80\% were accepted. Re-extraction was repeated up to 5 times; if the threshold was still not met, the attempt with the highest acceptance rate was retained. This threshold was chosen pragmatically rather than as an established benchmark, and other instantiations may set it differently.

\boldparagraph{Legal Database}
We organize the extracted data into a dual-index legal knowledge base comprising separate vector indexes for case facts and legal rules. Each fact and rule is embedded independently and stored alongside structured metadata identifying its source case, associated legal issues, and relationships to other extracted elements. This organization supports separate retrieval of relevant facts and rules while preserving their connections and source context. The resulting knowledge base supplies the retrieval-augmented legal assistant evaluated in Sec.~\ref{sec:evaluation}. {In our evaluation, we build separate knowledge bases from the 329 extracted decisions: RQ1 and RQ2 index 220 decisions and hold out 80 others for RQ2, and RQ3 builds its original and mutated knowledge bases from a separate random sample of 200 decisions (Sec.~\ref{sec:evaluation}).} Owing to compute constraints, 29 decisions were not used in the analysis.

\boldparagraph{Applicability and Reuse}\label{sec:applicability} \approach{} applies to common-law jurisdictions that follow the doctrine of precedent, and supports reuse at two levels. Within the studied setting, the corrected annotations provide reference data for comparing extraction methods on the same decisions, and the expert assessments of the original outputs provide fixed labels for comparing extraction judges; new extractions need new expert judgments before they can serve as additional labelled examples. Across settings, the phase structure, representation, and review procedures (Table~\ref{tab:steps}) support new instantiations, but each new domain or jurisdiction needs its own reference data and renewed evaluation. Our evaluation (Sec.~\ref{sec:evaluation}) tests one downstream use of the extracted collection within Ontario estate law; reuse of the reference data by other methods, and applicability to other legal domains, remain to be evaluated.

\definecolor{sorcererevalblue}{HTML}{0057B8}
\providecommand{\evaledit}[1]{\textcolor{sorcererevalblue}{#1}}

\section{Evaluation}
\label{sec:evaluation}

We evaluate one downstream use of the Ontario instantiation: the automatically extracted collection as the knowledge layer of a retrieval-augmented legal assistant. (Sec.~\ref{sec:judge_eval} evaluates the extraction judge against the expert reference labels.) %
 We ask:
{\textbf{RQ1:} Does retrieving the extracted facts and rules improve judged answer quality, relative to the same model without retrieval, for questions about indexed decisions?
\textbf{RQ2:} Does it do so for questions about held-out decisions excluded from the retrieval indexes?
\textbf{RQ3:} How sensitive are the answers to small numerical perturbations and to meaning-reversing negations of the extracted facts?}

{For each question, we compare the RAG answer with that of the same backbone without retrieval, and a position-swapped pairwise answer judge (distinct from the extraction judge) compares the two on six criteria (Sec.~\ref{sec:judge}).}

\subsection{Models and Methods}
\label{sec:models-methods}

\begin{figure*}[t]
    \centering
    \includegraphics[width=\textwidth]{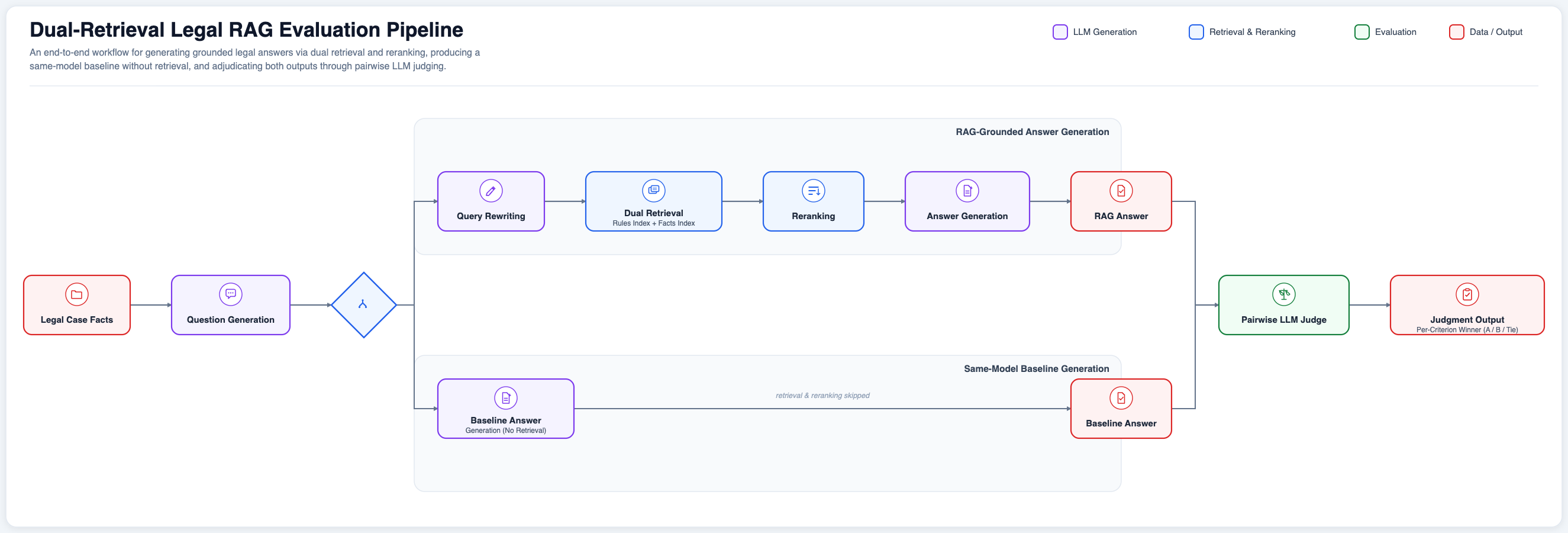}
    \caption{Evaluation pipeline. For each question generated from a decision's facts, the RAG condition rewrites the question into a retrieval query, retrieves candidates from the fact and rule indexes, reranks them, and generates a grounded answer. The baseline answers the same question with the same backbone and no retrieval. A pairwise answer judge compares the two answers in both orders.}
    \label{fig:eval_pipeline}
    \vspace{-0.1in}
\end{figure*}

{Fig.~\ref{fig:eval_pipeline} presents the downstream evaluation pipeline, comprising dual-index retrieval, relevance reranking, grounded answer generation, and pairwise answer evaluation.}

\boldparagraph{Dual-Index Legal Knowledge Base} \label{sec:dual-vector-db}We construct two vector indexes from the legal artifacts extracted from our
corpus of Ontario estate-law decisions: one containing
\emph{case facts} and the other containing \emph{legal rules}. This separation
allows the retrieval pipeline to distinguish factually analogous situations
from potentially applicable legal principles, rather than representing both
artifact types in a single, undifferentiated retrieval space.

We independently encode the textual content of each artifact using a 4-billion-parameter embedding model, \texttt{Hanno-Labs/dinghy-law-4b-v1}\footnote{\url{https://huggingface.co/Hanno-Labs/dinghy-law-4b-v1}}, designed for legal text that produces
2,560-dimensional representations. %
We selected it for its legal-domain specialization and its reported performance on legal tasks in the Massive Text Embedding Benchmark~\cite{muennighoff2023mteb}.

Each indexed artifact retains the structured metadata produced during
extraction, including its artifact type, source-case identifier, associated
legal issues, and extracted relationships between facts and rules. In
particular, each fact preserves links to the rules associated with it in the
source decision. These links maintain provenance and preserve part of the
decision's extracted legal structure, rather than reducing the corpus to an
unrelated collection of text passages.

At retrieval time, the query is submitted independently to both
indexes. This produces separate candidate sets for factual analogies and legal
rules, which are subsequently combined and jointly reranked. Retrieving from
the indexes separately prevents one artifact type from dominating the initial
candidate set, while joint reranking allows the pipeline to prioritize the
evidence most relevant to the question regardless of its type. \supp{S5} gives a worked example of how the retrieved
facts and rules are jointly reranked and used during answer generation.

\boldparagraph{Question Generation and Query Rewriting}
\label{sec:question-query} Based on feedback from the legal scholar, we generate evaluation questions from the facts extracted from the source decisions. Each question is
phrased as a concrete estate-law problem from the perspective of a person
seeking legal guidance and requires the application of one or more principles
contained in the corresponding decision. Question generation is performed only
to construct the evaluation dataset and is not part of the inference pipeline.

At inference time, we rewrite each question as a concise, retrieval-oriented
query to improve the relevance of the retrieved facts and rules. The rewritten
query is used for retrieval and reranking, while the original question is
retained for answer generation. This separation allows the system to optimize
retrieval without changing the problem presented to the answer generator.

We use Claude Sonnet~4.6~\cite{anthropicClaudeSonnet46} for both question
generation and query rewriting, with temperature $=0.7$ and a maximum output
length of 2,048 tokens.

\boldparagraph{Retrieval and Reranking}
\label{sec:retrieval-reranking} For each rewritten query, we independently retrieve the top-$n$ candidates from
the fact index and the top-$n$ candidates from the rule index. The resulting
pool of up to $2n$ artifacts is passed, together with the rewritten query, to a
relevance reranker. The reranker assigns each artifact a relevance score from
1 to 10, where 10 indicates the highest relevance, and retains the top-$k$
artifacts as context for answer generation.

This two-stage process separates broad candidate discovery from
precision-oriented selection. Independent retrieval ensures that both factual
analogies and legal rules are represented in the candidate pool, while joint
reranking prioritizes the artifacts most relevant to the question and limits
irrelevant context presented to the generator.

We use Gemma 4 E4B model~\cite{team2026gemma} as the reranker
throughout the experiments, keeping the reranking model and its configuration
fixed across both answer-generation backbones. In our experiments, we set
$n=50$ for each index and $k=15$.

\boldparagraph{Grounded Answer Generation}
\label{sec:generation} The answer generator receives the original question and the top-$k$ reranked
artifacts. Its prompt directs the model to identify the applicable legal rules,
apply them to the relevant facts, state a clear conclusion, and provide
practical next steps. Retrieved facts supply contextual evidence, while legal
claims must be supported by the retrieved rules and cited using their artifact
identifiers. If the retrieved evidence is insufficient to resolve an issue,
the model is instructed to state that limitation rather than introduce an
unsupported rule, conclusion, or citation. We evaluate the pipeline using two generation backbones: Gemma 4
E4B~\cite{team2026gemma} and Claude Sonnet~4.6~\cite{anthropicClaudeSonnet46}. For both backbones, we set the temperature to $0$ to minimize stochastic variation and encourage consistent, focused responses grounded in the supplied evidence. We set the maximum output length to 4,096 tokens to provide sufficient capacity for complete legal analysis. For both backbones, retrieval and reranking settings and the extracted knowledge are identical.

\boldparagraph{Matched No-Retrieval Baselines}
\label{sec:baseline}{For each question, the baseline uses the same generation backbone and decoding configuration as the corresponding RAG system but receives only the question, with no retrieved artifacts or reranking output. The comparison holds the generation model and decoding settings fixed while comparing the complete RAG and no-retrieval configurations. Their prompts also differ (\supp{S4.4}); observed differences therefore cannot be attributed solely to access to the extracted knowledge.}

\boldparagraph{Answer Judge}
\label{sec:judge}We evaluate the quality of the answer using a pairwise anonymous
system {LLM-as-a-judge protocol {(see Sec.~S5.5 in the \supp{})}, following prior work on model-based preference evaluation~\cite{zheng2023judging}.} To distinguish it from the extraction judge of Sec.~\ref{sec:judge_eval}, we call this the \emph{answer judge}.
We use Amazon Nova Pro v1~\cite{amazonNova} as the answer judge model, accessed
through Amazon Bedrock using the model identifier
\texttt{amazon.nova-pro-v1:0}. For each comparison, the answer judge receives the
original question and two candidate answers labeled A and B, without being
informed which system produced either answer. We set the temperature to $0$ to
reduce stochastic variation and the maximum output length to 4,096 tokens.

The answer judge evaluates the two answers independently using six criteria which were validated by the legal scholar: \textbf{(1) Accuracy}: correctly states and applies Ontario estate law to the circumstances described in the question; \textbf{(2) Groundedness}: supports its legal claims with the available facts or identifiable legal authority and avoids fabricated or unsupported propositions. {This criterion assesses support expressed in the answer; it does not directly measure how the generator used retrieved artifacts;} \textbf{(3) Completeness}: addresses the material legal issues, applicable exceptions, competing interpretations, and relevant procedural considerations; \textbf{(4) Actionability}: provides a clear conclusion and concrete, case-specific next steps; \textbf{(5) Neutrality}: avoids unsupported advocacy and fairly represents relevant competing positions; and \textbf{(6) Internal consistency}: presents analysis, conclusions, and recommendations that are mutually consistent and free from contradiction.

To mitigate position bias, we evaluate each answer pair twice. The first
evaluation assigns the baseline and RAG answers to positions A and B,
respectively, while the second reverses their positions. We map both decisions
back to the originating systems for each criterion. If the two evaluations
identify the same system as the winner, we record a win for that system;
otherwise, we record a tie. The answer judge is instructed to assess each criterion
independently and not to reward an answer solely for its length, reducing
position, verbosity, and cross-criterion halo effects. All win rates reported below are computed per criterion over decisive comparisons only, excluding ties; values above 50\% favour the first-named configuration.

\subsection{RQ1: Utility of Extracted Legal Knowledge}
\label{sec:rq1}

\boldparagraph{Experimental Setup}
\label{sec:rq1-setup} We construct the fact and rule indexes from 220 Ontario estate-law decisions.
We sample 80 of these decisions and generate two questions from each, yielding
160 evaluation questions. Each question is answered by both our pipeline and
the matched no-retrieval baseline using each of the two generation backbones.
{The paired comparison holds the generation backbone and decoding configuration fixed, while the RAG and no-retrieval conditions differ in access to extracted knowledge and in their generation prompts (Sec.~\ref{sec:baseline}).}

{Because the 80 decisions are also indexed, RQ1 is a \emph{closed-corpus} evaluation: retrieval may surface artifacts from the source decision itself, so RQ1 tests whether extracted knowledge is preserved and usable, not generalization to unseen decisions (RQ2).}

\boldparagraph{Results}\label{sec:rq1-results} {As the RQ1 columns of Table~\ref{tab:rq1_results} show, the answer judge preferred} the retrieval-grounded answers on five of six criteria with both backbones. Accuracy win rates were 73.5\% (Gemma~4 E4B) and 91.1\% (Sonnet~4.6), and internal-consistency win rates 78.2\% and 88.6\%. Groundedness showed the largest gains (93.7\% and 92.2\%), although this criterion partly rewards the rule identifiers that only the RAG condition can cite (Sec.~\ref{sec:rq2-threats}). Gains in completeness and actionability depended on the backbone: Gemma benefited substantially on both (75.8\% and 76.1\%), whereas Sonnet's advantage was smaller (65.3\% and 55.1\%), possibly because its baseline already provides detailed practical guidance. Neutrality was near parity (47.3\% and 52.6\%), consistent with the pipeline's aim of improving access to legal evidence rather than changing how answers present competing positions.

\boldparagraph{Answer to RQ1} {Within the indexed corpus, the RAG configuration is preferred on most answer-quality criteria with both backbones, most consistently for accuracy, groundedness, and internal consistency.}

\begin{table}[t]
\centering
\caption{Win rate (\%) of the dual-index RAG pipeline against the matched same-model no-retrieval baseline, excluding ties. RQ1: 160 questions from 80 indexed decisions. RQ2: 160 questions from 80 held-out decisions. Higher is better.}
\label{tab:rq1_results}\label{tab:rq2_results}
\begin{tabular}{lcccc}
\toprule
& \multicolumn{2}{c}{\textbf{RQ1 (Indexed)}} & \multicolumn{2}{c}{\textbf{RQ2 (Held-Out)}} \\
\cmidrule(lr){2-3}\cmidrule(lr){4-5}
\textbf{Criterion} & \textbf{Gemma 4 E4B} & \textbf{Sonnet 4.6} & \textbf{Gemma 4 E4B} & \textbf{Sonnet 4.6} \\
\midrule
Accuracy             & 73.51 & 91.09 & 68.21 & 70.53 \\
Groundedness         & 93.71 & 92.22 & 91.60 & 83.96 \\
Completeness         & 75.78 & 65.27 & 54.80 & 65.52 \\
Actionability        & 76.12 & 55.08 & 65.11 & 51.66 \\
Neutrality           & 47.31 & 52.63 & 43.63 & 48.10 \\
Internal consistency & 78.23 & 88.60 & 71.53 & 76.95 \\
\bottomrule
\end{tabular}
\end{table}

\subsection{{RQ2: Transfer to Held-Out Decisions Within the Domain}}
\label{sec:rq2}

\boldparagraph{Experimental Setup}
\label{sec:rq2-setup} We evaluate RQ2 on a disjoint set of 80 Ontario estate-law decisions excluded from the 220 decisions used to build the indexes, so retrieval has no access to facts, rules, or metadata extracted from them. We generate two questions per held-out decision (160 in total) and otherwise follow the RQ1 procedure, with the same pipeline, baselines, answer judge, and criteria. RQ2 thus tests whether knowledge extracted from other decisions supports questions about decisions outside the knowledge base. {Held-out decisions may still appear in the models' pretraining data. Using the same backbone holds its pretrained parameters fixed across conditions, but does not establish that the decisions were unseen during pretraining.}

\boldparagraph{Results}\label{sec:rq2-results} {The RQ2 columns of Table~\ref{tab:rq2_results} show the same pattern as RQ1,} with RAG preferred on five of six criteria for both backbones. Accuracy win rates were 68.2\% (Gemma) and 70.5\% (Sonnet), internal-consistency win rates 71.5\% and 77.0\%, and groundedness 91.6\% and 84.0\%. Completeness and actionability again varied by backbone (54.8\% and 65.1\% for Gemma; 65.5\% and 51.7\% for Sonnet), and neutrality remained slightly below parity (43.6\% and 48.1\%). Most win rates are lower than in RQ1, as expected when retrieval cannot surface artifacts from the source decision, but the advantages in accuracy, groundedness, and internal consistency persist.

\boldparagraph{Answer to RQ2} {For decisions excluded from the indexes, the RAG configuration using artifacts from other decisions is preferred on most answer-quality criteria, most consistently for accuracy, groundedness, and internal consistency. Effects on completeness and actionability depend on the backbone, and retrieval does not improve neutrality. The results support transfer of extracted knowledge to questions about held-out decisions within Ontario estate law; they do not establish generalization across legal domains or jurisdictions.}

\subsection{RQ3: Sensitivity to Extraction Mutations}
\label{sec:rq3}

\boldparagraph{Mutation Strategies}
\label{sec:rq3-mutations} We introduce two mutation strategies that represent different forms of
variation in extracted factual knowledge.%

\boldparagraph{Similarity mutation} We perturb extracted monetary values by approximately 0.05\%, such as changing \$\!197{,}000 to \$\!197{,}100. {We keep the perturbation small so that it tests robustness to minor extraction variation without changing the legal analysis, which can turn on amounts such as the size of the estate.}

\boldparagraph{Negation mutation} We minimally rewrite facts linked to legal rules so that they express the
opposite meaning. For example, ``no one has made a claim'' becomes ``someone
has made a claim.'' {This preserves the fact's wording while reversing its legal meaning, testing whether semantic extraction errors propagate to the answer.}

\boldparagraph{Experimental Setup}
\label{sec:rq3-setup} We uniformly sample 200 of the 329 decisions without replacement and apply each mutation strategy to their extracted knowledge. From the same 200 decisions, we construct three dual-index knowledge bases: one containing the original extractions, one containing the numerically perturbed extractions, and one containing the negated extractions. The two mutation strategies are evaluated separately and are never combined. We then randomly sample 80 of these 200 decisions and generate two questions per decision, producing 160 questions. The same questions are reused across all three knowledge bases. For each generation backbone, every question is answered once using the original knowledge base and once using each mutated knowledge base. All retrieval, reranking, generation, and decoding settings remain unchanged.
The answer judge described in Sec.~\ref{sec:judge} compares each answer produced from the original extractions with the corresponding answer produced from a mutated knowledge base. This paired design controls for the question, source decisions, model backbone, and inference configuration, thereby isolating the effect of the knowledge mutation. Table~\ref{tab:rq3_results} reports the win rate of the original-extraction configuration.

\boldparagraph{Results}
\label{sec:rq3-results}
Small numeric perturbations yield near-parity results on all criteria except neutrality. Negation affects the backbones differently. With Sonnet~4.6, answers from the original extractions are preferred on every criterion (62.1\%--67.5\% excluding neutrality), consistent with a model that integrates retrieved facts into its analysis and therefore propagates a corrupted premise. With Gemma~4 E4B, win rates stay near parity (47.6\%--51.8\% excluding neutrality). Because the mutations alter facts but not rules, this suggests that Gemma's gains in RQ1 and RQ2 come mainly from the retrieved rules. Neutrality favours the original extractions in every configuration, including the 0.05\% similarity mutation (63.2\% and 85.7\%). Because so small a change is unlikely to make an answer less balanced, we attribute this mainly to instability of the answer judge on this criterion and do not interpret it as an effect of the mutations.

\begin{table*}[t]
\centering
\caption{Win rate (\%) of the original-extraction configuration against the
corresponding mutated-extraction configuration across 160 questions. Ties are
excluded independently for each criterion. Values above 50\% favour the
original extractions.}
\label{tab:rq3_results}
\begin{tabular}{lcccc}
\toprule
& \multicolumn{2}{c}{\textbf{Gemma 4 E4B}}
& \multicolumn{2}{c}{\textbf{Sonnet 4.6}} \\
\cmidrule(lr){2-3}
\cmidrule(lr){4-5}
\textbf{Criterion}
& \textbf{Similarity}
& \textbf{Negation}
& \textbf{Similarity}
& \textbf{Negation} \\
\midrule
Accuracy             & 50.00 & 50.00 & 50.66 & 63.15 \\
Groundedness         & 51.85 & 51.76 & 50.66 & 66.19 \\
Completeness         & 51.85 & 47.56 & 53.62 & 65.27 \\
Actionability        & 55.29 & 50.56 & 52.00 & 67.53 \\
Neutrality           & 63.15 & 67.53 & 85.70 & 86.93 \\
Internal consistency & 49.25 & 50.00 & 50.63 & 62.05 \\
\bottomrule
\end{tabular}
\end{table*}

\boldparagraph{Answer to RQ3} {Small numeric perturbations of extracted facts leave judged answer quality near parity on every criterion except neutrality. Negating extracted facts reduces judged quality on every criterion for Sonnet~4.6 but not for Gemma~4 E4B. Sensitivity to factual extraction errors therefore depends on how strongly the answer generator uses the retrieved facts, which also makes factual fidelity of the extracted artifacts more important for stronger generators.}

\subsection{Threats to Validity}
\label{sec:rq2-threats}

\boldparagraph{Construct validity}
We evaluate the extracted artifacts through downstream answer quality rather than their direct use by requirements engineers. Answer quality is assessed by an LLM judge rather than legal experts, introducing known position, verbosity, and self-preference biases~\cite{zheng2023judging,wang2024large,panickssery2024llm}. We mitigate these through position swapping, criterion-wise evaluation with instructions to ignore length, and a judge from a different model family. Without reference answers, accuracy still depends on the judge's knowledge of Ontario law, while groundedness partly rewards identifiers available only to the RAG condition; we therefore treat accuracy as the principal indicator.

\boldparagraph{Internal validity}
Our comparison evaluates the complete RAG pipeline, so gains cannot be attributed to individual components. We mitigate differences in model capacity by using matched baselines with the same backbone and decoding settings. The RAG and baseline prompts nevertheless differ beyond retrieval, which may affect completeness and actionability. Questions generated from our extracted facts may also favour retrieval, particularly in RQ1; RQ2 mitigates this by excluding source decisions from the retrieval indexes. Expert validation used shared criteria and a common validation interface, but five experts assessed disjoint cases, preventing inter-annotator agreement. Errors may also remain in the automatically extracted knowledge base{; the extraction judge was validated on only 16 decisions, and its rejection precision for rule--fact pairings was 0.61}. {Neutrality judgments appear unstable (Sec.~\ref{sec:rq3-results}), so we do not draw conclusions from that criterion.}

\boldparagraph{External validity}
We study one legal domain and common-law jurisdiction. Case-selection criteria make this scope explicit, but favour settled precedent and do not guarantee that all retained rules reflect current law. Evaluation questions are synthetic, and results may differ for real queries, other domains or jurisdictions, and other models. We partially mitigate model dependence by evaluating two generation backbones; broader applicability remains to be studied.

\section{Related Work}
\label{sec:related}

\boldparagraph{Legal requirements engineering}
Legal requirements engineering has developed methods for extracting rights, obligations, and constraints from regulations~\cite{otto2007addressing,breaux2008analyzing}, assessing requirements for legal compliance~\cite{massey2010evaluating}, and automating extraction and analysis using NLP, machine learning, and, more recently, LLMs~\cite{kiyavitskaya2008automating,zeni2015gaiust,sleimi2018automated,torre2020ai,amaral2022ai,abualhaija2022automated,hassani2024rethinking}. These approaches primarily target statutes and regulations. In contrast, \approach{} derives requirements from judicial precedent and preserves the material facts to which rules were applied, together with issue--rule--fact relationships, to capture their contextual interpretation.

\boldparagraph{Case-based legal reasoning and legal text analytics}
Case-based systems such as HYPO and CATO represent precedents through factual factors and reason by analogy~\cite{ashley1990modeling,aleven2003using,ashley2017artificial}. Legal NLP has instead addressed tasks including judgment prediction, legal understanding, decision structuring, summarization, and IRAC-style reasoning~\cite{chalkidis2019neural,chalkidis2022lexglue,kalamkar2022corpus,xu2021toward,guha2023legalbench,kang2023can}. \approach{} builds on the same fact-sensitive view of precedent but extracts expert-validated issues, rules, facts, and their mappings from decisions, producing structured artifacts for requirements engineering rather than prediction or summarization.

\boldparagraph{Retrieval-augmented generation for legal tasks}
RAG has been applied to statutory and case-based legal question answering~\cite{louis2024interpretable,wiratunga2024cbr}, with recent work studying legal retrieval~\cite{pipitone2024legalbench} and structure-aware retrieval~\cite{edge2024local}. Reliability nevertheless remains challenging, including hallucinated or unsupported legal content~\cite{dahl2024large,magesh2024hallucination}. Unlike approaches that retrieve passages from legal documents, our evaluation retrieves typed facts and rules while preserving their explicit relationships and provenance. RAG is not a contribution of \approach{}; it provides an extrinsic evaluation of the utility of the derived requirements artifacts.

\boldparagraph{LLM-as-a-judge}
LLM-based evaluation is increasingly common but susceptible to position, verbosity, and self-preference biases~\cite{gu2026survey,zheng2023judging,wang2024large,panickssery2024llm}. We mitigate these threats through position swapping, criterion-wise evaluation, and judges from different model families. We use an extraction judge to assess extracted artifacts against expert labels and an answer judge to compare downstream answers.

\section{Conclusion}
\label{sec:conclusion}

We presented \approach{}, a systematic methodology for deriving contextual legal requirements from judicial precedent in common-law jurisdictions. \approach{} combines precedent-aware case selection, expert annotation and validation, and LLM-assisted extraction to capture legal issues, rules, and material facts while preserving their relationships and traceability to source decisions.

We instantiated \approach{} for Ontario estate-planning case law. The instantiation produced expert-validated ground truth for 22 decisions, an extraction judge whose rejection recall on 16 held-out decisions ranged from 0.71 to 0.88 across artifact types, and legal artifacts extracted from 329 decisions. Used for retrieval, these artifacts improved judged legal accuracy over the same models without retrieval for questions about both indexed and held-out decisions, and negating their facts degraded the stronger model's answers, indicating that those answers depend on the extracted content. Future work will evaluate answers with legal experts, instantiate \approach{} in other legal domains and jurisdictions, and translate the extracted artifacts into explicit, testable requirements.

\vspace{-5pt}
\section*{Data Availability}
The supplementary material (Supplementary Material S1--S5) and a replication
package are available at \cite{FSE-Artifact}. The replication package contains the
extraction, judge, and evaluation prompts; the expert-validated ground truth and
the experts' assessments of the original extractions; the extracted knowledge
base; and the evaluation outputs, including win/tie/loss counts.
Full texts of
decisions obtained under an institutional database licence are not
redistributed.

\bibliographystyle{ACM-Reference-Format}
\bibliography{ref}

\end{document}